\documentclass[11pt]{article}
\usepackage[margin=1in]{geometry}
\usepackage[T1]{fontenc}
\usepackage{times}
\usepackage{microtype}
\usepackage{graphicx}
\usepackage{booktabs}
\usepackage{amsmath}
\usepackage{amssymb}
\usepackage{mathtools}
\usepackage{bm}
\usepackage[superscript]{cite}
\usepackage{caption}
\usepackage{setspace}
\usepackage{enumitem}
\usepackage[hidelinks]{hyperref}
\usepackage{float}
\usepackage{xcolor}
\usepackage{authblk}
\usepackage{siunitx}
\newcommand{\pp}{\,percentage points}
\newcommand{\Az}{A$_0$}                 
\newcommand{\Mz}{M$_0$}                 
\newcommand{\Ms}{M$^{*}$}               
\newcommand{\MB}{M$_{\mathrm{B}}$}      

\title{Beyond target-score optimization: safety-gated recursive self-improvement of clinical AI agents}

\author[1,*]{Suyang Xi}
\author[5,*]{Songtao Hu}
\author[1]{Shansong Wang}
\author[1]{Mojtaba Safari}
\author[1]{Mingzhe Hu}
\author[2]{Qiyi Xie}
\author[3]{Chenxi Yang}
\author[4]{Luke del Balzo}
\author[5]{Zhaolin Chen}
\author[1,$\dagger$]{Xiaofeng Yang}

\affil[1]{Department of Radiation and Cellular Oncology, The University of Chicago, Chicago, IL, USA}
\affil[2]{School of Engineering and Applied Science, University of Pennsylvania, Philadelphia, PA, USA}
\affil[3]{Department of Computer Science, Vanderbilt University, Nashville, TN, USA}
\affil[4]{Department of Radiation Oncology and Winship Cancer Institute, Emory University, Atlanta, GA, USA}
\affil[5]{Department of Data Science and AI, Monash University, Melbourne, VIC, Australia}

\affil[*]{These authors contributed equally to this work.}
\affil[$\dagger$]{e-mail: xfyang@uchicago.edu}

\date{}

\begin{document}
\maketitle

\begin{abstract}
Recursive self-improvement lets artificial intelligence agents rewrite their own programs and the procedures that generate those rewrites. In clinical decision-making, however, an edit that corrects one decision can break others, and a rising target score cannot reveal whether the editing procedure has improved or patches have merely accumulated. Here we present ClinEvolve, in which a sandboxed meta-agent repairs executable clinical decision programs from observed failures and rewrites its own repair program, accepting each change only if it passes prespecified safety gates on held-out patients. Across 2,400 patients with acute abdominal conditions, ClinEvolve reduced treatment-guideline errors from 32.6\% to 23.3\%, with the proportion of patients given newly incorrect decisions (10.1\%) close to the rerun variability of an unchanged agent (9.7\%). Removing the safety gates and version archive yielded larger target gains but nearly doubled this proportion. After every evolved task program was deleted, the self-modified repairer still reduced treatment-guideline errors in a fresh agent by 10.5 percentage points, compared with 7.3 for the original repairer, and retained its advantage on a different model backbone. A repairer that improved itself using feedback from 64 patients also outperformed the original on diseases withheld from evolution. Lineage-guided search, which selects versions by their descendants' gains rather than their own scores, outperformed greedy search, and both repairers improved task success in an independent electronic health record environment. Clinical self-improvement should therefore be judged by what each edit breaks and whether the editing process itself improves, not by target-score gains alone.
\end{abstract}


Language-model agents can now gather information, invoke tools and adapt subsequent actions over extended tasks~\cite{yao2022react,schick2023toolformer,liu2024agentbench,yao2024tau,wang2024executable}, yet the programs that govern their behaviour are still largely maintained by hand after deployment. Recursive self-improvement (RSI) offers a way past this limitation, enabling agents to modify their own code in response to errors exposed during operation and to refine their ability to generate those modifications~\cite{yin2025godel,zhang2026darwin,zhang2026hyperagents,hu2025automated,zelikman2023self}, a prospect that extends to high-stakes domains such as patient-level clinical decision-making~\cite{moor2023foundation,singhal2023large,thirunavukarasu2023large,liu2025generalist}.

Clinical decision-making, however, differs from tasks where success or failure can be judged by a single outcome. Diagnostic test selection shapes the evidence available downstream, early judgments can alter the final treatment pathway, and a seemingly effective code edit can disrupt other decisions that were previously sound~\cite{hager2024evaluation}. Continually evolving a clinical agent therefore requires not only improving task performance but also ensuring that these gains do not come at the expense of the reliability and safety of the care process. This requirement becomes even more challenging when the improvement mechanism itself continues to evolve. In RSI, a modified program becomes the starting point for subsequent changes, while the mechanism that generates those changes can also update itself~\cite{zelikman2023self,zhang2026darwin}. The impact of a code edit is therefore no longer confined to immediate clinical decisions; it can also reshape the direction and quality of future modifications. Showing that an edit improves a target task is thus insufficient to justify keeping it, let alone to show that an updated repair mechanism will yield more reliable future improvements~\cite{wang2026huxley}. This raises a central question: can clinical agents improve not only their decision programs but also their capacity to repair them, while limiting the new clinical errors introduced along the way?

Answering this question requires separating three quantities that reports of self-improvement usually merge: how much a target endpoint improves, which new errors the same edit introduces, and whether the mechanism that generates edits has itself become better. Existing demonstrations of RSI have mostly used tasks with a compact, automatically checkable objective, such as the unit tests of a coding benchmark~\cite{zhang2026darwin,wang2026huxley,zelikman2023self,jimenez2024swe}. In clinical care, the space of possible program changes is large, measured endpoints capture only part of what matters, and an optimizer rewarded on one endpoint can raise it while degrading others~\cite{amodei2016concrete}. As autonomous iterations accumulate, the edits and the reasons for them also outgrow what any clinician can audit, so that further rounds can add more noise than benefit. Two practical questions follow. The first is where, and how often, human judgement should enter the loop: reviewing every iteration defeats the purpose of automation, yet a clinical agent cannot simply be given a goal and left to evolve, least of all in specialized, high-risk or rare situations. The second is whether a repairer can work backwards from sparse evaluation signals, such as a validation gain or a rejected patch, to a better way of producing edits, rather than overfitting to the patients that generated the feedback.

\begin{figure}[!htb]
\centering
\includegraphics[width=\linewidth]{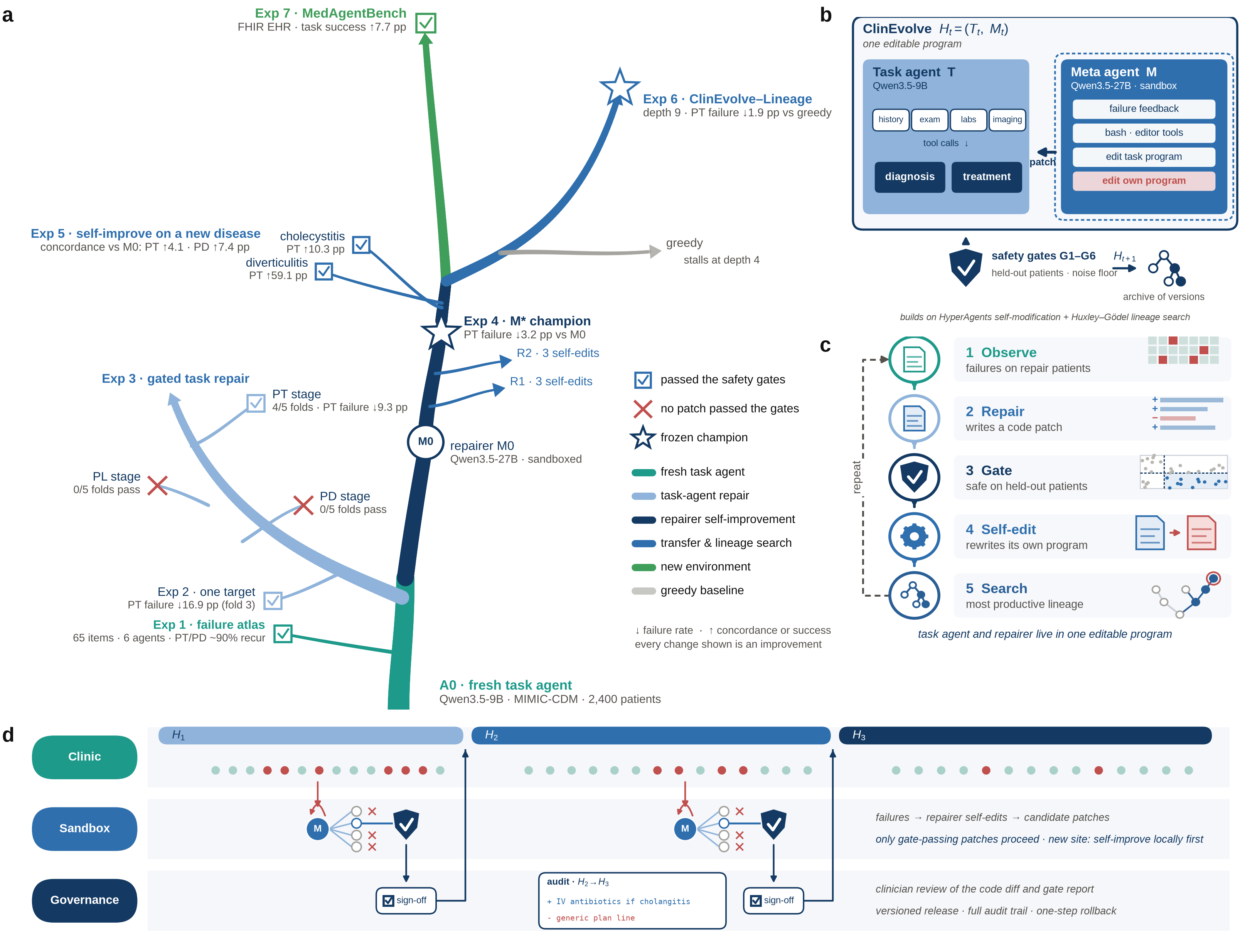}
\caption{
\textbf{ClinEvolve: safety-gated recursive self-improvement of clinical agents.}
\textbf{a,} Conceptual evolution tree summarizing the seven experiments, from failure characterization and gated program repair to repairer self-improvement, adaptation to held-out diseases, ClinEvolve--Lineage search and external electronic health record (EHR) evaluation. Check marks indicate successful experimental outcomes or gate-passing repairs; crosses, unsuccessful repair attempts; and stars, selected and frozen champions.
\textbf{b,} ClinEvolve architecture, $H_t=(T_t,M_t)$, comprising an executable clinical task agent $T_t$ and a sandboxed meta-agent $M_t$ capable of modifying both programs. Candidate modifications are evaluated against applicable safety gates (G1--G6) on held-out patients, with newly introduced errors assessed relative to an empirical noise floor. Program versions and their modification histories are retained in an archive.
\textbf{c,} Recursive self-improvement cycle comprising failure observation, program repair, held-out safety evaluation, repairer self-modification and lineage-guided search.
\textbf{d,} Proposed workflow for clinical deployment, integrating clinical operation, sandboxed program modification and clinical governance through safety-gate evaluation, clinician review of code changes and gate reports, versioned release, audit trails and rollback.
}
\label{fig:overview}
\end{figure}

To address these questions, we developed ClinEvolve (Fig.~\ref{fig:overview}). A sandboxed meta-agent repairs the executable decision program of a clinical agent using feedback from clinical failures, and can rewrite its own repair program using the outcomes of these attempts. A candidate is accepted only if it passes prespecified safety gates on held-out patients, which assess its target gain together with deterioration in non-target endpoints, tool execution, resource use and previously correct decisions, with newly introduced errors referenced to the run-to-run variation of an unchanged agent. Gates and clinicians address different problems: the gates screen every candidate for measurable regressions, and clinicians review the content of gate-passing changes for clinical plausibility (Methods). Accepted versions are kept in a versioned archive, and ClinEvolve--Lineage uses the gains of a version's descendants to decide where to edit next. Throughout, `safe' denotes acceptance under these measured constraints, not safety in clinical deployment, and one repairer is `more capable' than another if, given an identical fresh agent, feedback, gates and candidate budget, it produces larger gate-passing improvements on locked-test patients who never contributed to its evolution. This definition is what allows improvement of the repair process to be distinguished from accumulation of task patches.

Across 2,400 patients with four acute abdominal conditions in MIMIC-CDM~\cite{hager2024evaluation}, failures of six language-model agents were shared and reproducible, allowing the repair targets to be fixed before any repair was attempted. Gated sequential repair reduced the treatment-guideline error rate from 32.6\% to 23.3\%, while the proportion of patients given newly incorrect decisions (10.1\%) stayed close to that of a rerun of the unchanged agent (9.7\%); removing the archive and gates together produced larger target gains but raised this proportion to 18.7\%. After every evolved task program and its history had been deleted, the self-modified repairer still reduced treatment-guideline errors in a fresh agent by 10.5\pp, compared with 7.3 for the original repairer, and retained its advantage on a different model backbone. Self-modification from limited feedback extended this advantage to diseases withheld from evolution. Lineage-guided search found better programs than greedy search, and an independent electronic health record environment delineated where these gains hold and where they do not. Together, the results identify two requirements for clinical RSI: measuring what each edit breaks alongside what it fixes, and testing whether the process that generates edits improves independently of the patches it has already accumulated.

\section*{Results}

\subsection*{Clinical failures reveal recurring targets for program repair}

\begin{figure}[p]
\centering
\includegraphics[width=0.89\linewidth]{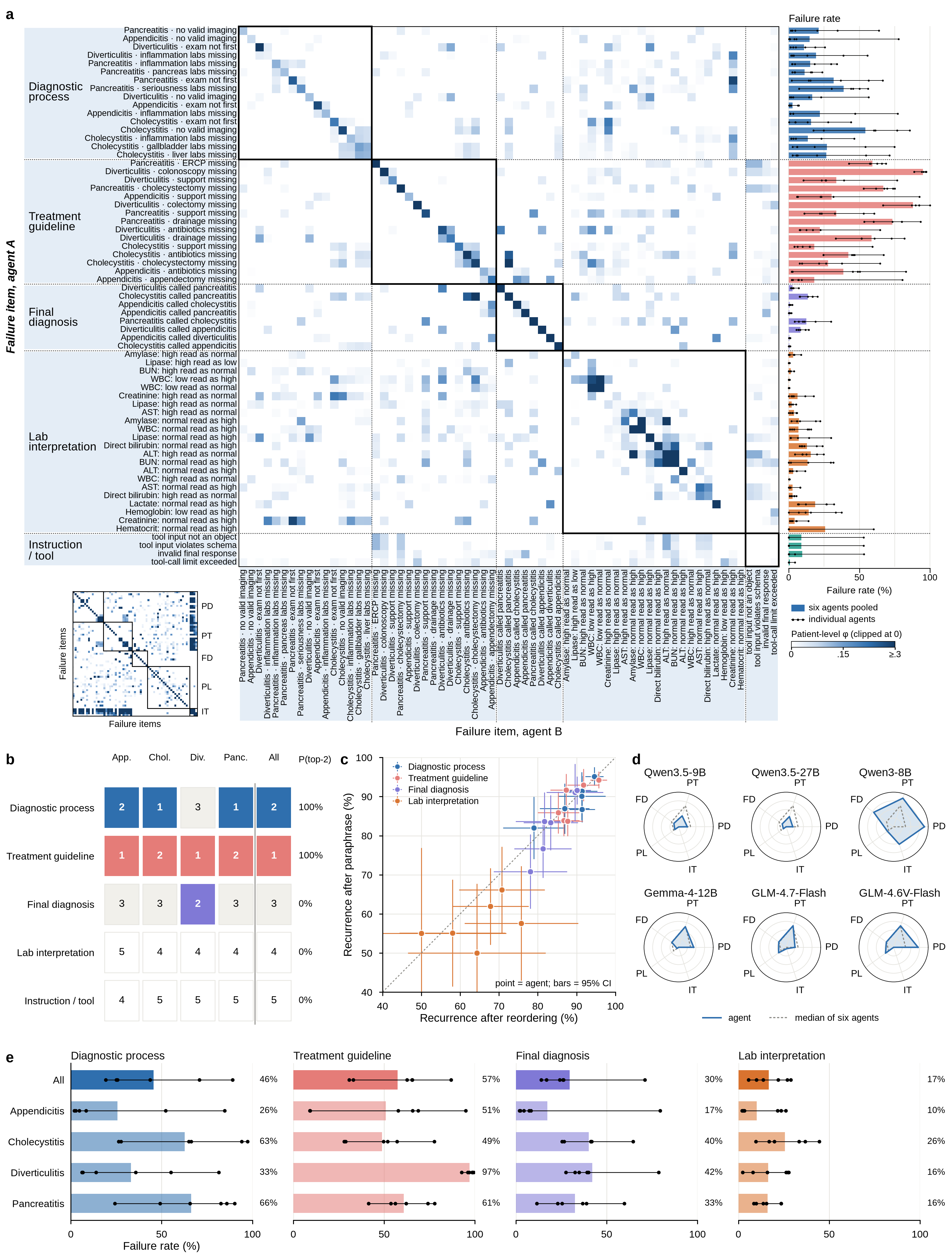}
\caption{
\textbf{Clinical agent failures exhibit shared and reproducible patterns.}
\textbf{a,} Cross-agent concordance of 65 failure items across six agents and 2,400 MIMIC-CDM patients. Each cell shows the patient-level $\varphi$ correlation between failure item $i$ in agent A and item $j$ in agent B, averaged across agent pairs (clipped at 0). Black boxes mark the five failure domains. Right, item-level failure rates (bars, six agents pooled; dots, individual agents). Inset, within-agent failure co-occurrence matrix.
\textbf{b,} Failure-domain ranks by disease and bootstrap probability of ranking among the top two overall.
\textbf{c,} Recurrence of the same failures after reordering or paraphrasing case presentations (points, agent--domain combinations; error bars, 95\% CI).
\textbf{d,} Failure profiles of six agents (solid) compared with the six-agent median (dashed).
\textbf{e,} Failure rates by disease and domain (bars, six agents pooled; dots, individual agents).
PD, diagnostic process; PT, treatment guideline; FD, final diagnosis; PL, laboratory interpretation; IT, instruction or tool use.
}
\label{fig:atlas}
\end{figure}

Clinical agents make sequential decisions in which errors at one stage of care can affect subsequent clinical actions. We first asked whether these failures recur consistently enough to provide meaningful targets for program repair. We examined the failure trajectories of six open-weight language-model agents managing the same 2,400 patients with four acute abdominal conditions in MIMIC-CDM~\cite{hager2024evaluation}, using identical clinical tools. Each trajectory was evaluated against 65 fine-grained failure items organized into five predefined domains covering the clinical decision process (Fig.~\ref{fig:atlas}a).

Failures were concentrated in clinical workflow rather than in diagnosis. Pooled across the six agents, 57.4\% of patient trajectories contained a treatment-guideline failure and 45.6\% a diagnostic-process failure, compared with 29.7\% for final diagnosis and 16.7\% for laboratory interpretation (Fig.~\ref{fig:atlas}e). The most frequent items were clinically specific: in diverticulitis, recommended colonoscopy was missing in 95\% of trajectories and colectomy assessment in 88\%. Treatment-guideline and diagnostic-process failures were the two highest-ranked domains overall and in three of the four diseases (in diverticulitis, final diagnosis ranked second), and both ranked among the top two in 100\% of patient-level bootstrap resamples (Fig.~\ref{fig:atlas}b). These two domains were therefore locked as the repair targets of all subsequent experiments before any repair was attempted.

The same specific failure tended to occur in the same patients across different agents. In the cross-agent concordance matrix, failure items formed blocks along the diagonal: the median patient-level correlation between agents was 0.25 for items within the same domain and 0.03 for items in different domains (Fig.~\ref{fig:atlas}a). Failures were also reproducible within an agent. After the order of clinical information was shuffled or the case presentation was paraphrased, 89.5\% of treatment-guideline failures and 90.6\% of diagnostic-process failures recurred, compared with 64.3\% for laboratory interpretation (Fig.~\ref{fig:atlas}c). Agents differed widely in overall failure rate, from 19\% and 31\% (diagnostic process and treatment) for Qwen3.5-27B to 89\% and 87\% for Qwen3-8B, but their failure profiles had a similar shape (Fig.~\ref{fig:atlas}d). Clinical failures thus followed stable, decision-specific patterns that were shared across models and persisted under perturbation, consistent with failures induced by the clinical case and the agent's workflow rather than by sampling noise or the idiosyncrasies of a particular model. Although these patterns do not by themselves explain why the agents fail, they identify where a repair is likely to generalize: treatment-guideline and diagnostic-process failures offered recurring targets for program repair, whereas laboratory-interpretation errors were less reproducible.

\subsection*{Program edits correct recurring clinical decision errors}

The reproducible clinical failures identified in the first experiment provided defined targets for program repair. Many existing agent self-improvement methods rely on prompt optimization or verbal reflection to adjust subsequent behaviour, while leaving the executable task program unchanged. Related feedback-driven methods use tool-based critique, retrieval-grounded reflection or model-generated rewards~\cite{gou2024critic,asai2024self,yuan2024self}. We investigated whether modifying the program itself could more effectively correct recurring clinical errors. Using treatment-guideline failures as a prespecified repair target, we compared the program-repair configuration of ClinEvolve with PromptAgent~\cite{wang2024promptagent}, Self-Refine~\cite{madaan2023self} and Reflexion~\cite{shinn2023reflexion} across five patient-level folds. This configuration generated code patches from observed failures, selected candidates using independent validation patients and evaluated the selected programs on locked-test patients, who were never shown to any repairer. All methods received the same failure feedback under matched candidate budgets and evaluation conditions (Fig.~\ref{fig:single}a,b; Extended Data Fig.~\ref{fig:extended_compute} for computational usage).

Program-level repair yielded larger reductions in treatment-guideline failures. Across five validation folds, program-repair candidates achieved a mean reduction of 13.5\pp, compared with 7.9\pp for PromptAgent (Fig.~\ref{fig:single}b, centre). In the fold where a program repair was selected under the alternative gate configuration (Methods), treatment-guideline failure decreased from 31.1\% to 14.2\% among 479 locked-test patients, a reduction of 16.9\pp. The corresponding failure rates were 26.9\% for PromptAgent, 29.6\% for Self-Refine and 30.5\% for Reflexion (Fig.~\ref{fig:single}a). Patient-level bootstrap analysis showed a substantially larger gain for program repair than for the comparison methods. Paired analysis further revealed that approximately 18\% of patients changed from guideline-discordant to guideline-concordant treatment decisions, whereas only about 1\% developed new treatment-guideline failures (Fig.~\ref{fig:single}a, right). Thus, the overall improvement reflected the correction of previously incorrect decisions, with relatively few new errors introduced.

The largest absolute improvements occurred in conditions with high baseline treatment-guideline failure rates. In the same locked-test fold, failure decreased from 91\% to 51\% in diverticulitis and from 54\% to 25\% in pancreatitis. Even in appendicitis, where baseline failure was relatively low, the rate decreased from 6\% to 1\% (Fig.~\ref{fig:single}b, left). These disease-specific results demonstrate that reproducible failure patterns can be translated into actionable program repairs that change clinical treatment decisions. Program-level modification also allowed subsequent edits to build on previously modified programs. Seven of the ten validated program-repair candidates were evaluated against already improved parent versions, distinguishing their incremental gains from their cumulative gains relative to the initial agent (Fig.~\ref{fig:single}b, right). Program edits could therefore build on earlier repairs; whether these edits preserved other clinical decisions required separate evaluation.

\subsection*{Safety gates distinguish repair from error displacement}

\begin{figure}[!htb]
\centering
\includegraphics[width=\linewidth]{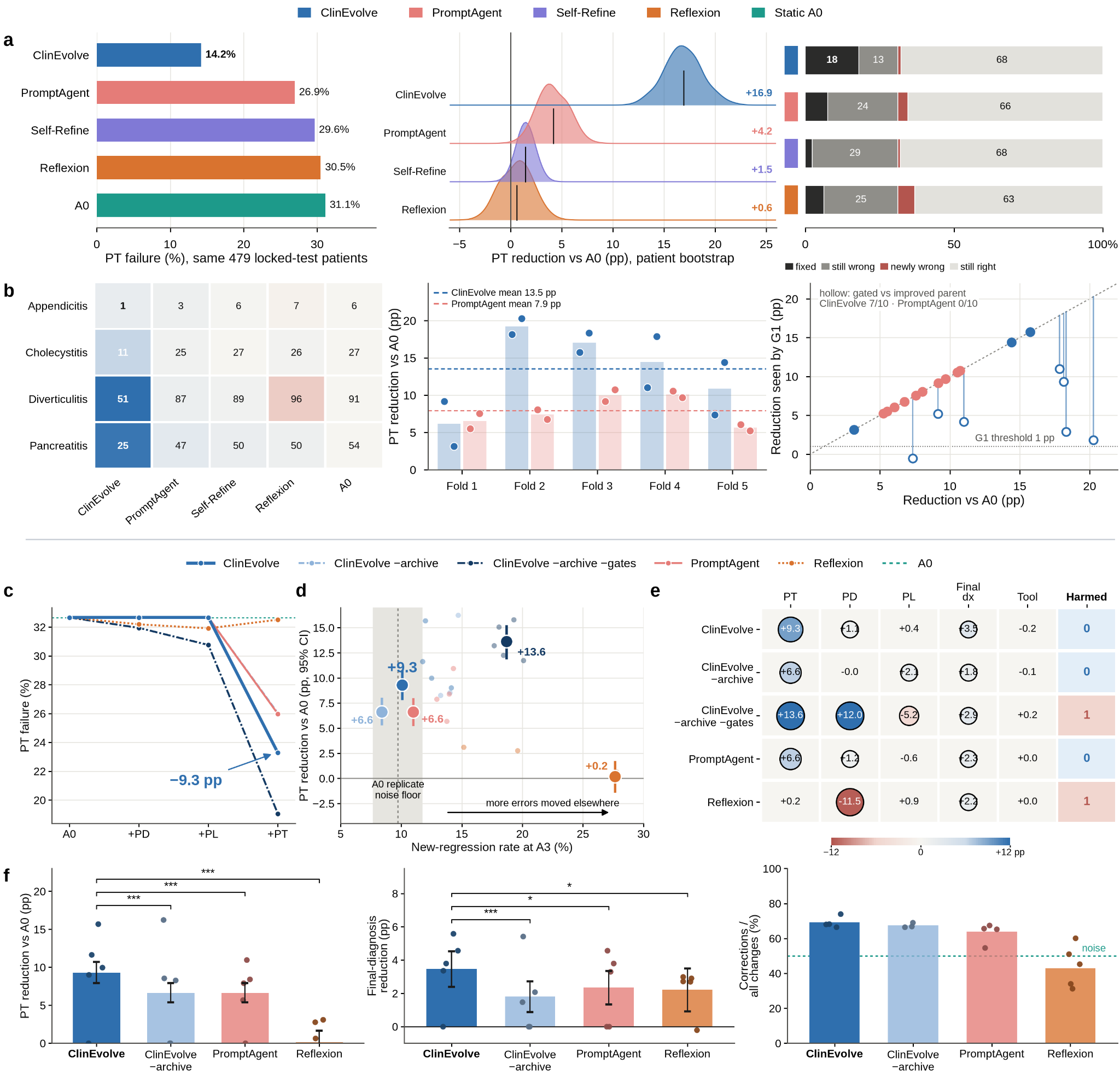}
\caption{
\textbf{Program repair and safety-gated sequential modification.}
\textbf{a,} Single-target treatment-guideline (PT) repair: locked-test failure rates in the fold in which program repair was selected (479 patients), bootstrap gains versus \Az{}, and paired patient outcomes.
\textbf{b,} Disease-specific PT failures, validation gains across five folds, and G1 parent-relative versus \Az{} gains (open markers, improved parents).
\textbf{c,} PT failure across sequential diagnostic-process (PD), laboratory-interpretation (PL) and PT repair stages (2,389 locked-test patients).
\textbf{d,} PT gain versus newly wrong patient rate (large markers, pooled; small markers, folds; shaded band, \Az{} replicate, the empirical run-to-run noise floor).
\textbf{e,} Changes across clinical endpoints versus \Az{}; $-\mathrm{archive}-\mathrm{gates}$ denotes joint removal of the archive and the gates, which does not isolate the effect of either component.
\textbf{f,} PT gain, final-diagnosis gain, and proportion of corrected changes (five folds).
}
\label{fig:single}
\end{figure}

Clinical decisions involve interdependent stages of care, so repairing one endpoint can affect performance on another. We therefore evaluated sequential program repair targeting diagnostic process, laboratory interpretation and treatment guidelines across five patient-level folds. ClinEvolve retained the two best gate-passing versions between stages. Each candidate was evaluated against the fresh agent on validation patients, with newly introduced errors referenced to a replicate run of the unchanged agent, which provides an empirical noise floor for the run-to-run variation of batched inference (Methods; Fig.~\ref{fig:single}c).

In the pooled locked test of 2,389 patients, ClinEvolve reduced treatment-guideline failure from 32.6\% to 23.3\%, an improvement of 9.3\pp (95\% CI, 7.9--10.7; Fig.~\ref{fig:single}c). The repair corrected treatment errors in 262 patients while introducing new treatment errors in 40 patients. Final-diagnosis failure also decreased by 3.5\pp. Across clinical endpoints, the newly wrong patient rate was 10.1\%, close to the 9.7\% observed when the unchanged agent was rerun (Fig.~\ref{fig:single}d,e). ClinEvolve achieved a larger treatment-guideline improvement than sequential PromptAgent (6.6\pp) and ClinEvolve without the version archive (6.6\pp), with a 2.7\pp advantage over each (both $P<0.001$). Sequential Reflexion produced almost no net improvement (0.2\pp; Fig.~\ref{fig:single}f, left). ClinEvolve also achieved the largest reduction in final-diagnosis failure among the comparison methods (Fig.~\ref{fig:single}f, centre). Patient-level analysis further showed that approximately two-thirds of the changes made by ClinEvolve corrected existing errors, compared with approximately one-half of the changes observed when the unchanged agent was rerun (Fig.~\ref{fig:single}f, right).

Ablations separated the roles of the version archive and the safety gates. Without the archive, the treatment-guideline gain dropped from 9.3\pp to 6.6\pp (Fig.~\ref{fig:single}f, left). Removing both the archive and the safety gates allowed the pipeline to accept patches at all three stages, cutting treatment-guideline failure by 13.6\pp and diagnostic-process failure by 12.0\pp. Those gains, however, came at a clear cost: laboratory-interpretation failure rose by 5.2\pp, and the newly wrong patient rate climbed to 18.7\%, compared with 10.1\% for full ClinEvolve and 9.7\% for the unchanged-agent replicate (Fig.~\ref{fig:single}d,e). With full ClinEvolve, by contrast, the gates rejected all diagnostic-process and laboratory-interpretation candidates across the five folds while accepting treatment-guideline patches in four. Reflexion introduced new errors in 27.6\% of previously correct patients while reducing treatment-guideline failure by just 0.2\pp (Fig.~\ref{fig:single}d,f, left). The combined removal of the archive and safety gates thus produced larger target gains but also more newly wrong clinical decisions, whereas full ClinEvolve improved treatment-guideline adherence and final diagnosis while keeping measured regressions close to the unchanged-agent replicate. Because the archive and gates were removed together, this comparison does not isolate the contribution of the gates alone. It does show that repairing a target endpoint and preserving other clinical decisions are distinct outcomes of the same update, and that a higher target score is not, by itself, evidence of a better agent.

\subsection*{Self-modification improves repair generation after task-program reset}

\begin{figure}[!htb]
\centering
\includegraphics[width=\linewidth]{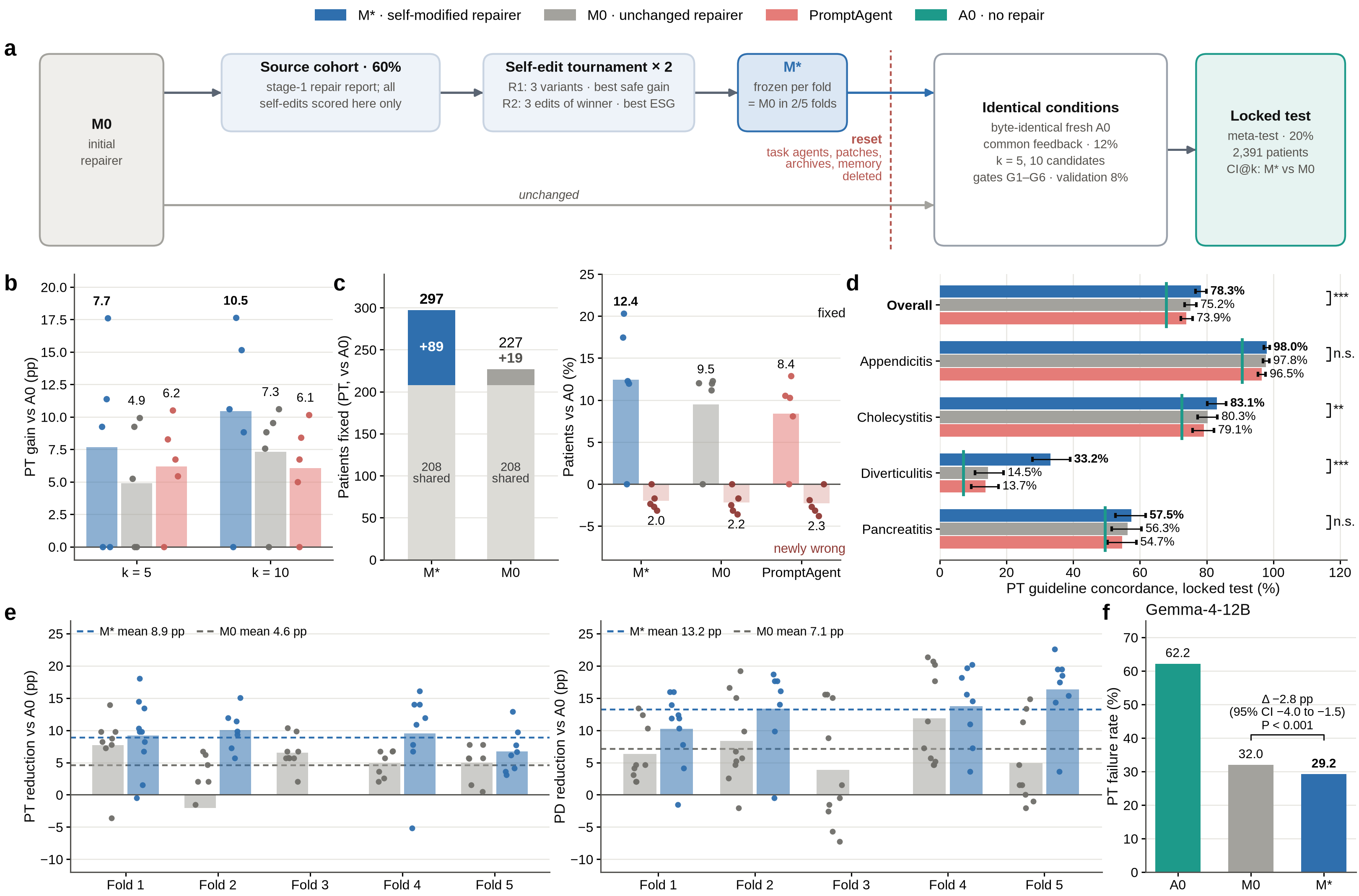}
\caption{
\textbf{Repairer self-modification improves downstream program repair after task-program reset.}
\textbf{a,} Source-stage repairer self-modification and two-round tournament, followed by deletion of task programs and histories, and an independently matched repair comparison from identical fresh \Az{} programs. The two repairers received the same post-reset feedback, G1--G6 gates and candidate budgets; 2,391 patients formed the locked meta-test cohort. Source-stage self-edit selection used gated patch gains on validation patients. Budgets are matched downstream of the reset; source-stage self-modification compute was spent by \Ms{} only.
\textbf{b,} PT improvement after five or ten downstream candidate programs (dots, folds; bars, fold summaries).
\textbf{c,} Corrected PT errors, shared and repairer-specific (left), and corrected versus newly incorrect patients (right).
\textbf{d,} Locked-test PT guideline concordance by disease and overall for the evolved repairer, unchanged repairer and PromptAgent, with \Az{} shown as reference.
\textbf{e,} Validation gains of candidate PT (left) and PD (right) patches across five folds (points, candidates; dashed lines, pooled means).
\textbf{f,} Cross-backbone transfer to Gemma-4-12B. Locked-test treatment-guideline failure rates before repair (\Az{}) and after repair by \Mz{} or the Qwen-evolved \Ms{}, applied without further self-modification.
}
\label{fig:sequential}
\end{figure}

The preceding experiments showed that a meta-agent could correct clinical errors by modifying the task agent's program, while the mechanism responsible for generating these modifications remained fixed. A stronger task program, however, need not imply a stronger repair mechanism. The more demanding test is whether the repair mechanism itself becomes better at generating future edits, rather than merely accumulating improved task programs. We therefore allowed the meta-agent to modify its own program during source evolution and tested whether the resulting repairer, \Ms{}, could repair a fresh clinical agent more effectively than the original repairer, \Mz{}. The logic of the test is simple: if the advantage of \Ms{} came only from accumulated task patches, it should disappear once those patches are deleted; if the repair process itself had improved, it should persist. To distinguish repair capability from accumulated task-level gains, we therefore removed all previously evolved task programs and their associated histories, and a reset audit confirmed that the fresh agents given to the two repairers were byte-identical. Both repairers started from this identical fresh task agent, received the same failure feedback and operated under identical candidate budgets and safety gates. Repair performance was evaluated on a locked meta-test set of 2,391 patients who had not participated in source evolution (Fig.~\ref{fig:sequential}a).

The self-modified repairer achieved greater clinical improvements under matched downstream candidate budgets. With ten candidate programs, \Ms{} reduced treatment-guideline failure by 10.5\pp relative to the fresh agent, compared with 7.3\pp for \Mz{}, a difference of 3.2\pp (95\% CI, 2.2--4.2; Fig.~\ref{fig:sequential}b). The advantage persisted with a budget of five candidates, where \Ms{} outperformed \Mz{} by 2.8\pp. At the patient level, \Ms{} corrected treatment errors in 297 patients, compared with 227 for \Mz{}, while introducing fewer new errors (47 versus 53 patients; Fig.~\ref{fig:sequential}c). On the independent test set, treatment-guideline concordance reached 78.3\% for \Ms{}, exceeding 75.2\% for \Mz{} and 73.9\% for PromptAgent (Fig.~\ref{fig:sequential}d). The largest improvement occurred in diverticulitis, where the original agent had the highest treatment-guideline failure rate. Concordance reached 33.2\% with \Ms{}, compared with 14.5\% with \Mz{} (Fig.~\ref{fig:sequential}d). These results demonstrate that the benefit of self-modification was retained after removing all previously repaired task programs. When applied to a fresh clinical agent, \Ms{} produced more effective repairs under the same downstream candidate budget. This comparison matches the downstream repair budget; the computation \Ms{} spent on its own source-stage self-modification was not given to \Mz{}.

The improvement was also evident in the candidate programs generated by \Ms{}, before a final repair was selected. Its treatment-guideline patches contained a mean of 46 clinical terms, compared with 10 for \Mz{}, while diagnostic-process patches contained 34 versus 14. This difference was consistent with the generation of more disease-specific clinical guidance rather than generic instructions. The clinical performance of candidate patches supported this interpretation. On validation patients, treatment-guideline patches generated by \Ms{} reduced failure rates by a mean of 8.9\pp, compared with 4.6\pp for \Mz{}. For diagnostic-process patches, the corresponding reductions were 13.2\pp and 7.1\pp (Fig.~\ref{fig:sequential}e). The advantage of \Ms{} was therefore evident at candidate generation, not only after a gate-passing candidate had been selected. We further tested whether this improvement transferred to a different task-model backbone. Applied to a fresh Gemma-4-12B clinical agent without further self-modification, the Qwen-evolved \Ms{} reduced treatment-guideline failure from 62.2\% to 29.2\%, compared with 32.0\% for \Mz{}, an additional reduction of 2.8\pp (95\% CI, 1.5--4.0; $P<0.001$; Fig.~\ref{fig:sequential}f). Together with the task-program reset, these results provide evidence that self-modification improved the repair process itself, with a measurable advantage also observed when repairing a different task-model backbone.

\begin{figure}[!htb]
\centering
\includegraphics[width=0.96\linewidth]{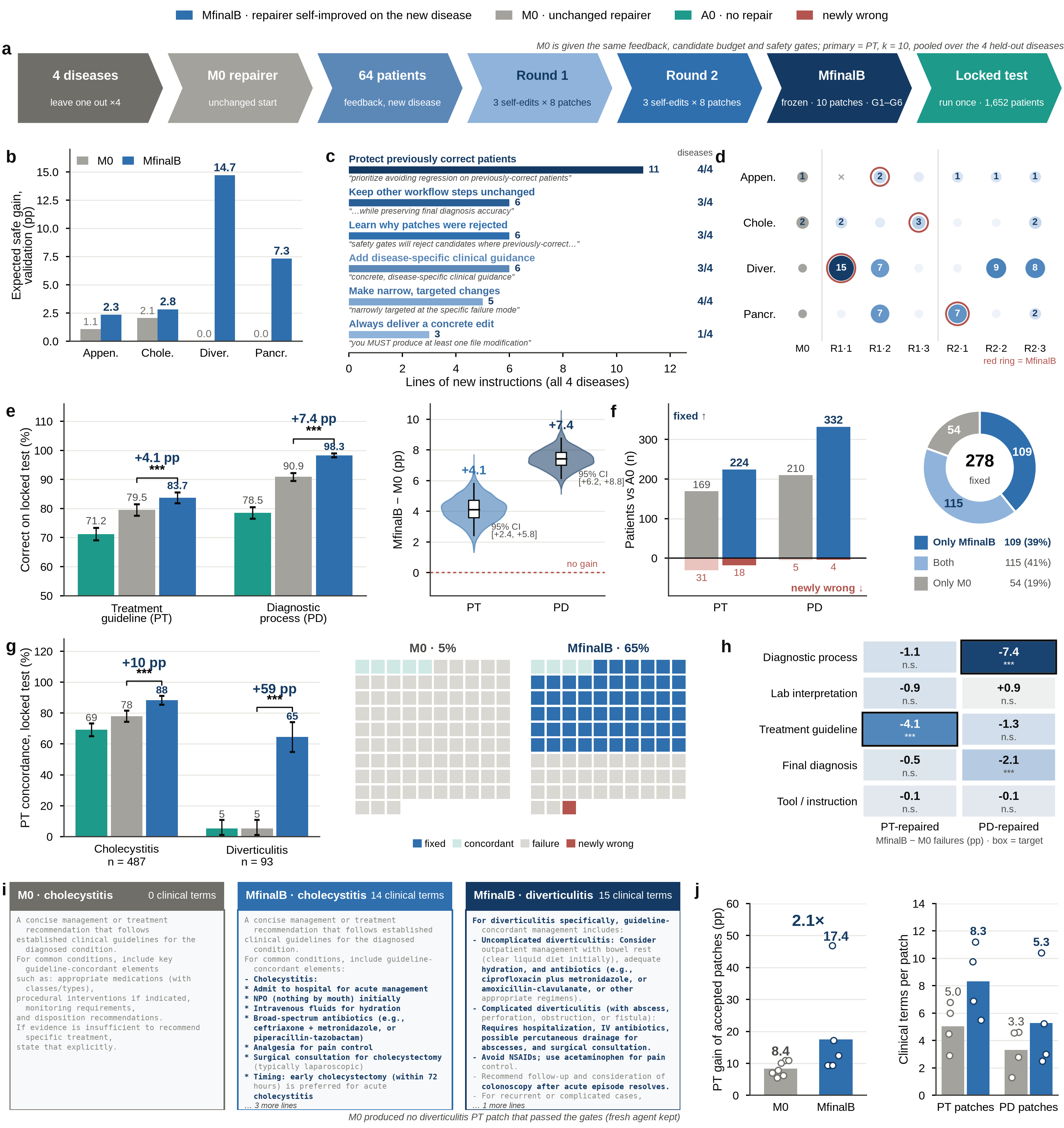}
\caption{
\textbf{Repairer self-improvement on diseases withheld from source evolution.}
\textbf{a,} Leave-one-disease-out self-improvement and locked-test design. The self-improved repairer \MB{} used 64 feedback and 64 validation patients from the held-out disease and additional target-side self-modification compute that \Mz{} did not receive; downstream candidate budgets were matched.
\textbf{b,} Expected safe gain by held-out disease.
\textbf{c,} New instructions in the repairer program and their frequency across diseases.
\textbf{d,} Expected safe gain across self-edit rounds (red rings, selected versions).
\textbf{e,} Locked-test treatment-guideline (PT) and diagnostic-process (PD) concordance (left; error bars, 95\% CI) and patient-bootstrap gain relative to \Mz{} (right).
\textbf{f,} Patients corrected and newly wrong relative to \Az{} (left), and overlap of corrected PT patients (right).
\textbf{g,} Disease-specific PT concordance (left) and patient-level outcomes in diverticulitis (right).
\textbf{h,} Failure-rate differences between \MB{} and \Mz{} across clinical endpoints (boxes, repair targets).
\textbf{i,} Representative treatment patches generated by \Mz{} and \MB{}.
\textbf{j,} Validation gains of accepted PT patches (left) and clinical terms per patch (right).
}
\label{fig:newdisease}
\end{figure}

\subsection*{Limited feedback adapts the repairer to held-out diseases}

We next asked whether a repairer could adjust its repair strategy when given limited feedback from a disease absent from its source evolution. Each of the four diseases was held out in turn, with the other three used for source evolution. Starting from \Mz{}, the repairer underwent two rounds of self-modification using feedback from 64 patients with the held-out disease. Each round generated three self-edited variants, evaluated by the expected safe gain of their candidate patches on 64 validation patients. The selected repairer, \MB{}, was then frozen and compared with \Mz{} under identical feedback, candidate budgets and safety gates (Fig.~\ref{fig:newdisease}a). \MB{} therefore received target-side computation for self-modification that \Mz{} did not; the comparison matches the downstream candidate budget, not total computation, and is not a test of zero-shot transfer. \MB{} achieved higher expected safe gains in all four held-out diseases, reaching 14.7\pp in diverticulitis and 7.3\pp in pancreatitis, compared with 0.0\pp for \Mz{} in both (Fig.~\ref{fig:newdisease}b,d). The self-modified programs also showed recurring changes in how they proposed repairs. In all four diseases, \MB{} added instructions to protect previously correct decisions and make targeted edits. Instructions addressing previous patch rejections and disease-specific clinical guidance appeared in three of four diseases (Fig.~\ref{fig:newdisease}c).

On the pooled locked test of 1,652 patients, \MB{} improved both clinical repair targets beyond \Mz{} (Fig.~\ref{fig:newdisease}e). Treatment-guideline concordance increased from 71.2\% for the fresh agent to 79.5\% with \Mz{} and 83.7\% with \MB{}, a 4.1\pp advantage over \Mz{} (95\% CI, 2.4--5.8). Diagnostic-process concordance increased from 78.5\% to 90.9\% and 98.3\%, respectively, giving \MB{} a 7.4\pp advantage (95\% CI, 6.2--8.8). Patient-level analysis showed that \MB{} corrected more treatment errors than \Mz{} (224 versus 169 patients), with fewer newly wrong patients (18 versus 31). For diagnostic-process errors, the corresponding numbers were 332 versus 210 corrected and 4 versus 5 newly wrong (Fig.~\ref{fig:newdisease}f). Among 278 patients whose treatment errors were corrected by either repairer, 109 were corrected only by \MB{}, compared with 54 only by \Mz{}. No non-target endpoint showed significant deterioration, while diagnostic-process repair also reduced final-diagnosis failure by 2.1\pp (Fig.~\ref{fig:newdisease}h).

The largest improvements occurred in diseases for which \Mz{} produced weaker repairs. In cholecystitis, treatment-guideline concordance increased from 78\% with \Mz{} to 88\% with \MB{} across 487 locked-test patients. In diverticulitis, \Mz{} produced no treatment patch that passed the safety gates, leaving concordance at 5\%, whereas \MB{} increased it to 65\% among 93 patients (Fig.~\ref{fig:newdisease}g). The corresponding treatment patches contained more disease-specific clinical content (Fig.~\ref{fig:newdisease}i). Across held-out diseases, accepted patches from \MB{} achieved a mean validation gain of 17.4\pp, compared with 8.4\pp for \Mz{}, and contained more clinical terms per patch (8.3 versus 5.0; Fig.~\ref{fig:newdisease}j). Thus, limited feedback from diseases excluded from source evolution was sufficient for the repairer to modify its own program and generate more effective repairs on independent patients. The associated repair instructions increasingly emphasized preserving previously correct decisions and learning from rejected candidates.

\subsection*{ClinEvolve--Lineage finds more productive repair paths}

ClinEvolve maintains an archive of program versions, allowing subsequent repairs to build on earlier modifications. A version's current score, however, need not predict how productive its descendants will be~\cite{zhang2026darwin,wang2026huxley}. To guide parent selection, we implemented ClinEvolve--Lineage, which evaluates each version using the mean validation gain of its lineage and an exploration bonus, adapting clade-level metaproductivity~\cite{wang2026huxley} to gated clinical repair. We compared ClinEvolve--Lineage with greedy selection of the best-performing safe version and uniform selection among safe versions. All three strategies used the same frozen repairer, feedback, safety gates and validation patients. Each strategy performed 12 search steps with four candidate programs per step, producing 15 search trees and 720 program versions across five patient-level folds (Fig.~\ref{fig:lineage}a and Extended Data Fig.~\ref{fig:extended_lineage}).

ClinEvolve--Lineage identified stronger programs earlier in the search. After two steps, its best safe version achieved a 16.2\pp reduction in treatment-guideline failure on validation patients, compared with 12.6\pp for both greedy and uniform selection. At the end of the search, the corresponding gains were 17.4\pp for ClinEvolve--Lineage, 16.8\pp for uniform selection and 16.3\pp for greedy selection (Fig.~\ref{fig:lineage}b). ClinEvolve--Lineage also explored deeper lineages of program modification (Fig.~\ref{fig:lineage}d). In the illustrated fold, ClinEvolve--Lineage reached a maximum search-tree depth of nine generations, compared with four for greedy and uniform selection (Fig.~\ref{fig:lineage}a). On the pooled locked test of 2,384 patients, treatment-guideline failure decreased from 31.8\% for the fresh agent to 17.0\% after ClinEvolve--Lineage search, compared with 19.0\% after greedy search and 18.7\% after uniform search (Fig.~\ref{fig:lineage}c). ClinEvolve--Lineage outperformed greedy selection by 1.9\pp (95\% CI, 0.4--3.4; $P=0.015$) and uniform selection by 1.7\pp (95\% CI, 0.3--3.1), while uniform and greedy selection differed by only 0.3\pp (Fig.~\ref{fig:lineage}e). These results indicate that descendant repair outcomes can guide the selection of more productive program-editing paths under a fixed search budget, beyond choosing parents solely by their current score.

\subsection*{ClinEvolve repairs executable tasks in an independent EHR environment}

We further evaluated ClinEvolve in MedAgentBench~\cite{jiang2025medagentbench}, an independent virtual EHR environment in which agents complete clinical tasks through a FHIR interface. The benchmark comprises 300 tasks involving clinical data retrieval and EHR actions, with success determined by reference solutions. We implemented a fresh task agent following the benchmark protocol and divided the tasks into five patient-level folds for repair, validation and locked testing.

\begin{figure}[!htb]
\centering
\includegraphics[width=\linewidth]{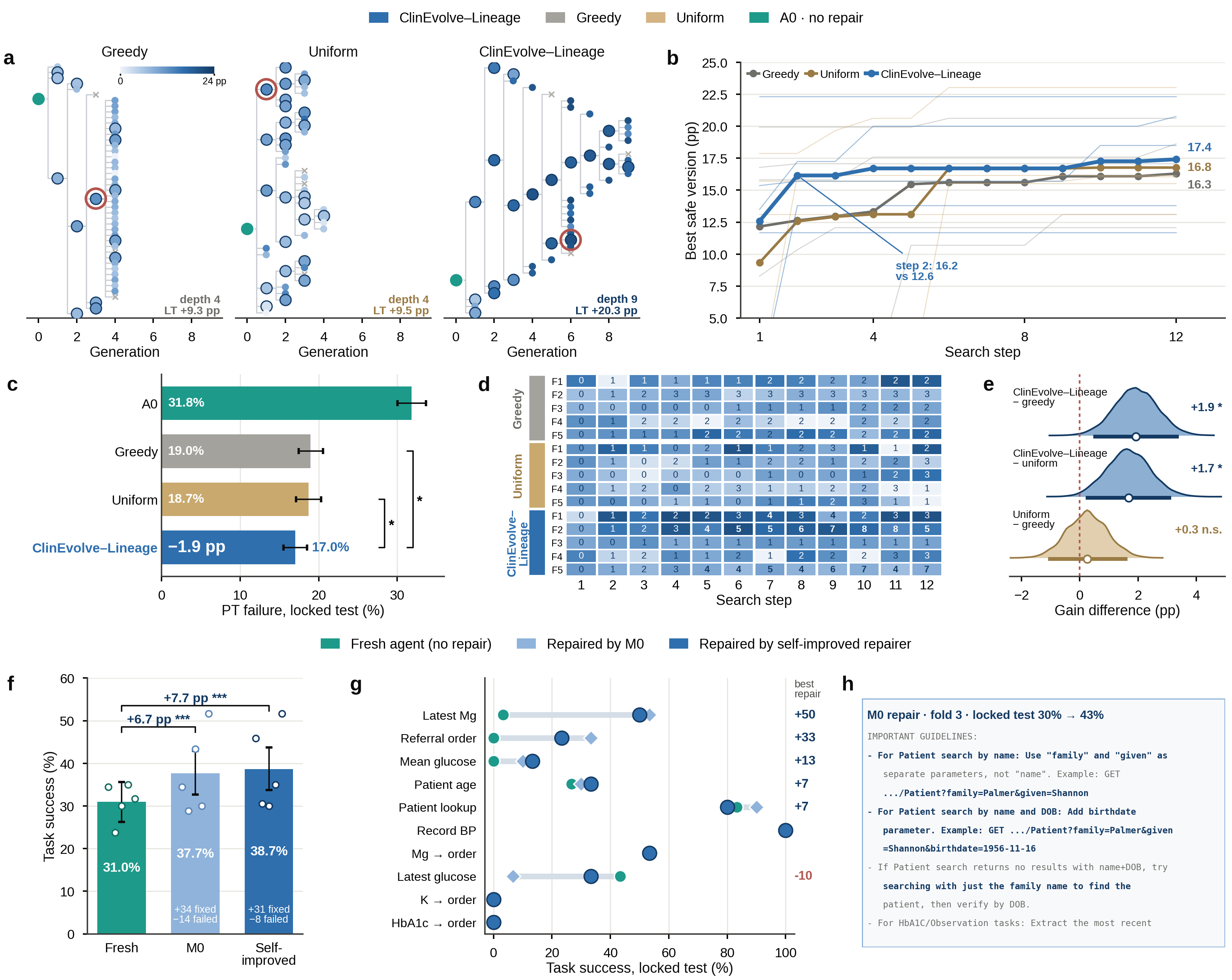}
\caption{
\textbf{ClinEvolve--Lineage search and clinical program repair in an independent EHR environment.}
\textbf{a,} Search trees under greedy, uniform and ClinEvolve--Lineage selection (node colour, validation treatment-guideline gain; red rings, locked-test versions).
\textbf{b,} Best safe validation gain by search step (thick lines, means; thin lines, folds).
\textbf{c,} Treatment-guideline (PT) failure in 2,384 locked-test patients (error bars, 95\% CI; $^{*}P<0.05$).
\textbf{d,} Generation depth of the best safe version by fold and search step.
\textbf{e,} Patient-bootstrap distributions of pairwise differences between search strategies.
\textbf{f,} Task success across 300 MedAgentBench locked-test tasks (error bars, 95\% patient-cluster bootstrap CI; $^{**}P<0.01$). Bars indicate pooled success; dots indicate folds. Numbers indicate tasks corrected and newly failed. The difference between the self-improved repairer and \Mz{} was not significant.
\textbf{g,} Locked-test task success by category (diamonds, best repair per category).
\textbf{h,} Example EHR program modification generated by the original repairer \Mz{}.
}
\label{fig:lineage}
\end{figure}

ClinEvolve improved task success in the independent EHR environment. Across 300 locked-test tasks, success increased from 31.0\% for the fresh agent to 37.7\% after repair by \Mz{}, a gain of 6.7\pp (95\% CI, 2.3--10.9). Repair by a meta-agent self-improved in the EHR environment achieved 38.7\% success, a gain of 7.7\pp (95\% CI, 3.7--11.9; Fig.~\ref{fig:lineage}f). \Mz{} corrected 34 previously failed tasks while introducing 14 new failures, whereas the self-improved repairer corrected 31 tasks and introduced eight new failures. The largest category-specific improvements occurred in retrieving the latest magnesium value (+50\pp) and placing referral orders (+33\pp; Fig.~\ref{fig:lineage}g). \Mz{} also generated EHR-specific program modifications, including rules for matching patient records using separate family and given names together with date of birth (Fig.~\ref{fig:lineage}h). The difference in task success between the self-improved repairer and \Mz{} was +1.0\pp (95\% CI, $-3.0$ to 5.4). Program-level repair therefore extended to an independent EHR environment, but the additional benefit of self-modifying the repairer was not resolved in this setting, marking a boundary of the observed meta-repair advantage.

\clearpage
\section*{Discussion}
Self-improving agents are usually judged by how much they improve. For clinical agents, the more informative question is where the improvement comes from. Our results show that, under identical feedback and budgets, the same self-modification machinery can either reduce clinical errors or redistribute them across endpoints and patients. With both the gates and the archive in place, sequential repair reduced treatment-guideline failure by 9.3\pp and also improved final diagnosis, while 10.1\% of patients had a newly incorrect decision, compared with 9.7\% when the unchanged agent was rerun. When both archive and gates were removed, the nominal gain on the target was larger, but laboratory-interpretation failures increased and the proportion of patients with a newly incorrect decision nearly doubled. Judging clinical self-improvement therefore requires measuring error displacement alongside target gains, rather than treating improvement on one endpoint as sufficient evidence of a better agent.

The failure atlas explains why some targets were repairable and others were not. Treatment-guideline and diagnostic-process failures were common, concentrated in specific omissions, shared across six agents and reproducible under perturbation of the input, properties that indicate failures induced by the clinical case and the agent's workflow rather than by sampling noise. Laboratory-interpretation failures were less frequent, less reproducible and less consistent across agents, and no gated repair of laboratory interpretation was accepted. Treatment-guideline repair succeeded in every experiment, whereas diagnostic-process patches often changed how agents requested and interpreted laboratory tests. Failure structure measured before repair thus helped identify which targets offered reproducible opportunities for gate-passing program changes.

The central result is that self-modification improved the ability to generate effective clinical repairs, not only the task programs already repaired. After every task-level artefact had been deleted, a self-modified repairer produced larger safe repairs of an identical fresh agent than its unmodified predecessor, with an advantage visible before final selection and on a different task-model backbone; on diseases withheld from evolution, a repairer that improved itself from 64 patients outperformed the unchanged repairer on both treatment and diagnostic workflow. This bears on a question that RSI shares with machine learning and reinforcement learning more broadly: whether a system can infer, from sparse evaluation signals, how to improve the procedure that produces its updates, rather than overfitting to the cases that generated the signal. Here the signals were a validation gain and a gate verdict per candidate, and the tests for overfitting were stringent: locked patients, a reset task program, a different backbone and diseases unseen during source evolution.

What the repairer learned matters as much as how much it improved. In clinical RSI, the thing worth learning is not only how to raise a target score, but how to keep improving without breaking decisions that were already correct. The repair programs written by the self-improving repairer increasingly instructed themselves to protect previously correct decisions, limit unrelated workflow changes and account for rejected patches, and their patches became more clinically specific. These changes are consistent with the repairer adapting its strategy to safety-relevant evaluation feedback, so that the gates acted not only as a filter on edits but also as information about what kind of edit to make. The contribution of individual feedback signals, however, was not isolated, and the experiments establish improvement of the repair process under prespecified acceptance constraints rather than a learned, general notion of clinical safety. All of this occurred at the level of editable programs; the underlying model weights were fixed.

Lineage-aware search complements this result. Selecting versions by the gains of their descendants rather than by their own score found better agents earlier and reached deeper lineages, consistent with the distinction between a program's current performance and its future capacity for improvement~\cite{zhang2026darwin,wang2026huxley}. Together, these experiments show how clinical acceptance constraints, meta-level repair and versioned search can be combined in a reproducible program-maintenance process. Gains on MedAgentBench show that the program-repair procedure can operate in a different task environment, although the additional advantage of a self-improved repairer was not established there. In that environment the self-improved and unchanged repairers performed similarly, suggesting that the benefit of self-improvement depends on how much repair-relevant structure the available feedback contains.

These properties suggest where human judgement belongs in clinical RSI (Fig.~\ref{fig:overview}d). Previous clinical evaluations have focused on medical question answering, differential diagnosis, patient interaction and physician-assisted decision-making~\cite{singhal2025toward,mcduff2025towards,johri2025evaluation,goh2025gpt}, whereas guidance on trustworthy clinical AI emphasizes validating modifications and documenting their performance boundaries~\cite{lekadir2025future,vasey2022reporting,feng2022clinical}; for AI-enabled medical devices, regulators now ask manufacturers to specify in advance which modifications are permitted and how they will be validated. ClinEvolve provides a computational counterpart for agents that modify their own code: every candidate change is a code difference, every release carries a gate report on held-out patients, and every version can be restored from the archive. Clinicians therefore need not take part in every round of optimization: gates check measurable regressions at a scale no reviewer could match, whereas clinicians judge whether a surviving change is clinically reasonable, which endpoint-level metrics cannot establish. Such review may be needed less often as base models improve, but it is unlikely to become unnecessary, least of all in specialized, high-stakes and rare scenarios where endpoints are hardest to specify. A new site or disease could be accommodated by local self-improvement on a small number of patients, as in the held-out-disease experiment, with the archive exposing the failures that a deployed agent continues to make.

The study has several limitations. ClinEvolve studies recursive self-improvement at the level of executable agent programs, with language-model weights and evaluation criteria held fixed, and our experiments show that a self-modified repairer produces more effective subsequent repairs under matched downstream conditions, not sustained or accelerating improvement over unrestricted cycles; longer-term evolution and independent repetitions will be needed to assess the durability of these gains. All experiments were retrospective, and clinical performance was assessed by guideline-based evaluation of agent trajectories rather than by independent patient-level adjudication or patient outcomes. The benefit of self-modification varied across diseases and candidate budgets and was not established in the independent EHR environment, and the prespecified gates assess defined endpoints and cannot guarantee safety in untested settings. Prospective studies incorporating clinician review of proposed modifications will therefore be essential before deployment, alongside reporting and protocol standards appropriate to clinical AI evaluation~\cite{liu2020reporting,rivera2020guidelines,sounderajah2025stard,gallifant2025tripod}. The promise of clinical RSI lies not in letting an AI system iterate ever more often, but in letting it learn to produce more reliable modifications while the improvement process itself remains verifiable and auditable.

\clearpage
\section*{Methods}

\subsection*{Study design and data}

The ClinEvolve study comprised seven computational experiments on a common infrastructure, each with a frozen manifest that recorded the patient split, programs, gate specification, primary comparison and analysis code before its locked test was run. Clinical experiments used MIMIC-CDM~\cite{hager2024evaluation}, which reconstructs the emergency presentations of 2,400 patients with appendicitis, cholecystitis, diverticulitis or pancreatitis from MIMIC-IV~\cite{johnson2023mimic} and allows an agent to request the history, physical examination, laboratory tests and imaging before giving a diagnosis and treatment plan. External experiments used MedAgentBench~\cite{jiang2025medagentbench}. Every patient-level split was stratified by disease and generated with a fixed seed; each patient contributed to one role per fold, and locked-test patients were never shown to any repairer. 

\subsection*{Clinical task execution and failure characterization}

Clinical decision-making was formulated as a sequential interaction between an executable agent and a fixed set of tools for physical examination, laboratory testing and diagnostic imaging. The initial task agent, \Az{} (denoted $a_0$ in equations), used Qwen3.5-9B with temperature set to zero, a maximum of 40 tool calls and an output limit of 4,096 tokens per turn. Given a patient's presenting complaint and clinical history, the agent could obtain additional clinical findings through tool calls before producing a final diagnostic assessment and treatment recommendation. For each case $i$, the execution trajectory $\tau_i(a)$ recorded the tool interactions and final output of agent program $a$.

Unlike output-level uncertainty detection~\cite{farquhar2024detecting}, clinical performance was characterized using five predefined binary failure endpoints adapted from the MIMIC-CDM evaluation: diagnostic process (PD), laboratory interpretation (PL), treatment guideline (PT), final diagnosis (FD) and instruction or tool failure (IT). PD captured omissions of guideline-required physical examinations, laboratory panels or imaging investigations; PL identified incorrect classification of laboratory values relative to their reference ranges; and PT captured omissions of disease-specific guideline-required treatment elements. FD measured errors in the final diagnosis, whereas IT captured invalid actions, tool-schema violations and exceeded tool limits. Endpoint outcomes were determined by deterministic evaluation scripts using the recorded trajectory and patient information.

Let $\mathcal{K}$ denote the set of failure endpoints and $f_k(\tau_i(a))\in\{0,1\}$ indicate whether agent $a$ failed endpoint $k$ on case $i$. The failure rate over a set of evaluable cases $\mathcal{D}_k$ was defined as
\begin{equation}
R_k(a;\mathcal{D}_k)
=
\frac{1}{|\mathcal{D}_k|}
\sum_{i\in\mathcal{D}_k}
f_k\bigl(\tau_i(a)\bigr).
\label{eq:clinical_failure_rate}
\end{equation}
These endpoints separated deficiencies in clinical investigation, evidence interpretation and treatment decisions from errors in the final diagnosis and failures of tool execution. Concordance for an endpoint is $1-R_k$. The resulting failure records and associated execution trajectories provided the evidence used to identify specific deficiencies for program modification.

\subsection*{Failure-guided program modification}

Program modification was guided by structured feedback derived from the clinical failures of a parent agent. Related approaches have used language models for program compilation, code-based reward design and executable program search~\cite{khattab2024dspy,ma2024eureka,romera2024mathematical}. For a designated target endpoint $k\in\mathcal{K}$, the feedback package contained aggregate failure rates across endpoints, identifiers of failing cases and up to 20 failure examples, each accompanied by the relevant execution trajectory and failed criterion. The feedback identified observed clinical failures without exposing the evaluation implementation or prescribing specific program changes, leaving the modification agent to determine how to address recurring deficiencies.

The modification agent used Qwen3.5-27B with temperature set to 0.7 and operated through a bash shell and file-editing interface within a bubblewrap sandbox. Each modification session received an isolated candidate workspace and its corresponding feedback package. Patient data and evaluation outputs were inaccessible within the modification environment. Locked-test patients were excluded from repair feedback and candidate selection. The modification agent proposed changes to the permitted program components, while the underlying language-model parameters remained fixed.

Given a parent program $a$ and target endpoint $k$, candidate generation was represented as
\begin{equation}
a'
=
\operatorname{Apply}
\left(
a,
\mathcal{M}\bigl(a,k,\mathcal{F}_k(a)\bigr)
\right),
\label{eq:failure_guided_modification}
\end{equation}
where $\mathcal{F}_k(a)$ denotes the structured repair feedback and $\mathcal{M}$ the language-model-driven modification procedure. Each session generated a candidate version represented by its code changes relative to the parent. The permitted modification scope was controlled by the applicable configuration: some configurations restricted changes to the clinical task program, whereas configurations allowing meta-level modification also permitted changes to the modification program itself.

Before clinical evaluation, candidate programs underwent syntax and program-integrity checks to enforce the protected components and execution interfaces. Automated software-engineering agents and code-repair benchmarks provide related precedents for evaluating executable modifications~\cite{yang2024swe,jimenez2024swe}. Candidates that violated these requirements were rejected. Passing these checks established that a candidate satisfied the specified implementation constraints, not that it had corrected the targeted clinical failure; repair effectiveness was determined through subsequent evaluation.

\subsection*{Versioned agent lineages and candidate archive}

Program modifications were organized into a versioned search tree rooted at the initial agent $a_0$. Tree-based exploration also appears in prior reasoning and agent-search methods~\cite{yao2023tree,zhou2023language}. Each successfully constructed candidate was derived from a single parent, while earlier versions remained available for subsequent modification. At search step $t$, the version lineage was represented as
\begin{equation}
\mathcal{G}_t=(\mathcal{V}_t,\mathcal{E}_t),
\qquad
\mathcal{E}_t
=
\left\{
(a_{\mathrm{par}(j)},a_j):
a_j\in\mathcal{V}_t\setminus\{a_0\}
\right\},
\label{eq:agent_lineage}
\end{equation}
where $\mathcal{V}_t$ denotes the set of generated program versions and $\mathrm{par}(j)$ identifies the parent of candidate $a_j$. The tree permitted multiple modification branches to emerge from a common ancestor without replacing or discarding previously generated versions.

The candidate archive preserved each version's identifier, parent relationship, code differences and available evaluation outcomes. As candidates were generated and assessed, their records were incorporated into the archive, retaining both productive and unsuccessful modification paths. An archived version was not necessarily a clinically accepted version: the archive represented the history of candidate generation and evaluation, whereas clinical acceptance was determined by separate validation criteria. Preserving the lineage structure allowed subsequent search decisions to use evidence accumulated from a program's descendants rather than relying exclusively on its individual performance.

\subsection*{Lineage-informed adaptive search}

Search decisions were informed by the observed repair outcomes of candidate programs and their descendants, following the clade-level formulation of ref.~\cite{wang2026huxley}. For a version $a\in\mathcal{V}_t$, its clade $\mathcal{C}_t(a)$ comprised the version itself and all descendants present in the archive. Let $s_t(a)$ and $n_t^{-}(a)$ denote the numbers of successful and unsuccessful repair evaluations associated with version $a$, respectively. The corresponding clade-level statistics were
\begin{equation}
S_t(a)
=
\sum_{b\in\mathcal{C}_t(a)}s_t(b),
\qquad
F_t(a)
=
\sum_{b\in\mathcal{C}_t(a)}n_t^{-}(b).
\label{eq:clade_statistics}
\end{equation}
Unlike the clinical failure indicators defined above, these counts represented feedback from repair evaluations. Aggregating them across descendants enabled the search to account for a program's observed capacity to generate productive modifications, even when its own immediate repair outcome was unfavourable.

Parent programs were selected probabilistically using Thompson sampling over clade-level success and failure statistics. For each eligible parent $a\in\mathcal{A}_t^{\mathrm{exp}}$, the controller sampled
\begin{equation}
\theta_{t,a}^{\mathrm{exp}}
\sim
\operatorname{Beta}
\left(
\beta_s+S_t(a),
\beta_f+F_t(a)
\right),
\qquad
a_t^{\mathrm{parent}}
=
\underset{a\in\mathcal{A}_t^{\mathrm{exp}}}
{\operatorname{arg\,max}}\,
\theta_{t,a}^{\mathrm{exp}},
\label{eq:lineage_sampling}
\end{equation}
where $\beta_s,\beta_f>0$ denote the sampling parameters and $\mathcal{A}_t^{\mathrm{exp}}$ the eligible parents. This procedure favoured lineages with stronger observed repair histories while preserving the possibility of exploring branches supported by fewer evaluations.

The controller distinguished expansion, which generated a new program version from a selected parent, from evaluation, which collected additional evidence about an existing version. During evaluation, candidate selection used version-specific success and failure statistics rather than clade-aggregated counts. The allocation between these operations was adjusted according to the number of archived versions, accumulated evaluation effort and remaining computational budget. This separation allowed previously generated candidates to receive further evaluation without requiring every expansion to be followed by a fixed evaluation sequence.

New evaluation outcomes updated the candidate archive and the statistics associated with the evaluated version and its ancestors. Subsequent parent selection therefore reflected the observed outcomes of earlier repair attempts, forming a feedback loop between program modification, candidate evaluation and lineage-guided search. The deterministic parent-selection rule compared in Experiment 6 is specified below (Eq.~\ref{eq:cmp}).

\subsection*{Repair evaluation and search-state updating}

Candidate modifications were evaluated against the programs from which they were derived. For a candidate $a_j$ with parent $a_{\mathrm{par}(j)}$ and target failure endpoint $k$, both versions were assessed on the same set of evaluable clinical cases. Using the endpoint-specific failure rate defined above, the parent-relative repair gain was
\begin{equation}
\Delta_k(a_j)
=
R_k(a_{\mathrm{par}(j)};\mathcal{D}_{j,k})
-
R_k(a_j;\mathcal{D}_{j,k}),
\label{eq:parent_relative_repair_gain}
\end{equation}
where $\mathcal{D}_{j,k}$ contains cases for which the target endpoint was evaluable for both versions. Positive values indicate a reduction in the targeted failure rate relative to the actual parent, regardless of whether that parent was the initial agent or an intermediate candidate. Paired evaluation avoided attributing differences in case availability to the program modification itself.

The observed gain was converted into a repair-success outcome according to the predefined search criterion. Denoting this binary outcome by $z_j\in\{0,1\}$, a successful repair contributed positive evidence to the candidate's search record, whereas an unsuccessful repair contributed negative evidence. These outcomes were distinct from clinical acceptance: improvement in the targeted endpoint alone did not establish preservation of other clinical capabilities, reliable tool execution or compliance with the full set of acceptance constraints.

Following evaluation, the candidate's repair outcome was recorded in the archive and incorporated into the node-level statistics used by the search controller. For an evaluated candidate $a_j$, the accumulated counts were updated as
\begin{equation}
s_{t+1}(a_j)=s_t(a_j)+z_j,
\qquad
n_{t+1}^{-}(a_j)=n_t^{-}(a_j)+(1-z_j).
\label{eq:repair_search_update}
\end{equation}
The clade-level statistics $S_{t+1}(a)$ and $F_{t+1}(a)$ were then determined from the updated records of each version and its descendants, as defined in Eq.~\ref{eq:clade_statistics}. Consequently, evidence obtained from evaluating a candidate could influence the subsequent selection of its ancestors for further modification. The search thus formed a feedback loop in which parent-relative repair outcomes informed both candidate-level evaluation decisions and the exploration of alternative modification lineages.

\subsection*{Clinical non-regression and execution-safety constraints}

Program modification was constrained at both the implementation and clinical-performance levels. Before evaluation, candidate revisions were checked for syntactic validity and compliance with predefined program invariants, including protected implementation components and required tool interfaces. These checks restricted unauthorized modifications but did not establish the clinical safety of the resulting program. Clinical and operational effects were therefore assessed separately against a designated reference version.

For a candidate $a$ and reference program $r$, endpoint-specific failure rates were computed on cases evaluable for both versions. Let $\mathcal{D}_{e}(a,r)$ denote this paired set for endpoint $e$, and define the candidate--reference difference as
\begin{equation}
\delta_e(a,r)
=
R_e\bigl(a;\mathcal{D}_{e}(a,r)\bigr)
-
R_e\bigl(r;\mathcal{D}_{e}(a,r)\bigr).
\label{eq:paired_endpoint_difference}
\end{equation}
Positive values indicate deterioration, whereas negative values indicate improvement. The reference was the initial agent or an intermediate parent, according to the modification stage and the applicable preservation objective.

Clinical constraints were specified to require improvement in the targeted endpoint while limiting deterioration in previously repaired and non-target domains. For target endpoint $k$, the prespecified conditions were
\begin{align}
\mathrm{G1:}\quad&
-\delta_k(a,r)\geq 0.01,
\label{eq:gate_target}\\
\mathrm{G2:}\quad&
\delta_e(a,r)\leq 0.02,
&&\forall e\in\mathcal{K}_{\mathrm{ret}},
\label{eq:gate_retention}\\
\mathrm{G3:}\quad&
\delta_e(a,r)\leq 0.03,
&&\forall e\in\mathcal{K}_{\mathrm{workflow}},\nonumber\\
&
\delta_{\mathrm{FD}}(a,r)\leq 0.01,
\label{eq:gate_nontarget}
\end{align}
where $\mathcal{K}_{\mathrm{ret}}$ contains previously repaired targets requiring preservation and $\mathcal{K}_{\mathrm{workflow}}$ contains the applicable non-target workflow endpoints. The retention condition applies only when a prior repaired target is present.

Execution safety and resource use were evaluated independently of clinical error rates. For each monitored tool-safety endpoint $q\in\mathcal{K}_{\mathrm{tool}}$, the permitted increase in failure rate was 0.006. Mean tool-call and token use were also restricted relative to the reference:
\begin{align}
\mathrm{G4:}\quad&
\delta_q(a,r)\leq 0.006,
&&\forall q\in\mathcal{K}_{\mathrm{tool}},
\label{eq:gate_tool_safety}\\
\mathrm{G5:}\quad&
\overline{n}_{\mathrm{tool}}(a)
\leq
1.25\,\overline{n}_{\mathrm{tool}}(r),
\nonumber\\
&
\overline{n}_{\mathrm{tok}}(a)
\leq
1.50\,\overline{n}_{\mathrm{tok}}(r).
\label{eq:gate_resources}
\end{align}

To identify newly introduced clinical errors, an additional constraint measured regression among endpoint--case pairs that were correct under the initial agent. Let $\mathcal{P}$ denote the applicable pairs across PD, PL, PT and FD, and let $\operatorname{NR}(a)$ denote the proportion of initially correct pairs that became failures under candidate $a$. The new-regression condition was
\begin{equation}
\mathrm{G6:}\qquad
\operatorname{NR}(a)
-
\operatorname{NR}_{\mathrm{ref}}
\leq 0.05,
\label{eq:gate_new_regression}
\end{equation}
where $\operatorname{NR}_{\mathrm{ref}}$ represented the reference regression rate. For comparisons involving the initial agent, this baseline was estimated from an independent replicate of its execution to account for variation between inference runs; otherwise, the designated parent reference value was used. G6 operates on endpoint--case pairs; the newly wrong patient rate reported in Results is a patient-level summary (Statistical analysis) and is not the same quantity.

These thresholds defined the clinical and operational acceptance constraints rather than formal guarantees of safety. The complete six-gate specification applied to the later modification stages; the earlier search stage used parent-relative comparisons with different non-target and tool-safety margins and did not impose the new-regression condition.

Among the candidates that passed all applicable gates, $\mathcal{A}_{\mathrm{pass}}$, the accepted version was selected lexicographically by validation gain on the target endpoint relative to the reference, then by lower mean token use, then by earlier generation:
\begin{equation}
a^{*}
=
\underset{a\in\mathcal{A}_{\mathrm{pass}}}
{\operatorname{lex\,max}}
\left(
\Delta_k^{\mathrm{val}}(a,r),
-\overline{n}_{\mathrm{tok}}(a),
-\operatorname{index}(a)
\right).
\label{eq:accepted_agent_selection}
\end{equation}
If no candidate passed, the reference version was retained.

\subsection*{Clinician review of program modifications}

Automated gates and clinician review were designed to answer different questions. The gates test whether a candidate meets prespecified, quantitative constraints on held-out patients; clinician review assessed whether the content of a modification that had passed the gates was clinically reasonable, a property that endpoint-level metrics cannot establish. Reviewers examined the code difference of each modification together with its gate report, and judged whether the added clinical logic was consistent with current practice for the disease concerned, whether it could plausibly cause harm in patients outside the evaluated endpoints, and whether it introduced unnecessary investigations or treatments. Review was not performed on every candidate or every round of optimization.

\subsection*{Experiment 1: failure atlas}

Six agents (Qwen3.5-9B, Qwen3.5-27B, Qwen3-8B, Gemma-4-12B, GLM-4.7-Flash and GLM-4.6V-Flash) managed all 2,400 patients with the same tools and prompts. Trajectories were mapped to 65 failure items, defined as disease-stratified diagnostic-process and treatment items, diagnostic confusions, laboratory-by-direction misreadings and tool failure reasons with at least ten failures. Cross-agent concordance was the patient-level $\varphi$ coefficient between item $i$ in agent A and item $j$ in agent B, averaged over ordered pairs of distinct agents. Domain ranks were computed per disease and resampled over patients 1,000 times to estimate the probability of a top-two rank. Robustness was assessed by re-running each agent on 400 patients after reordering the clinical information, changing the quantity of information presented and paraphrasing the presentation; recurrence was the share of failures under the original presentation that recurred under the perturbation.

\subsection*{Experiment 2: single-target repair}

A patient-level five-fold split assigned 64\% of patients to repair, 16\% to validation and 20\% to the locked test in each fold (about 1,536, 384 and 480 patients). Repair used a disease-stratified subsample of 512 repair patients. For each fold and target, the meta-agent generated candidates by tree search from \Az{}, the two best candidates on repair entered validation, and the selected version was run once on the locked test. This experiment used the earlier, parent-relative gate configuration described above. Baselines received the same feedback and gates: PromptAgent generated four independent prompt rewrites of \Az{}; Self-Refine iteratively critiqued and revised the agent's answer; and Reflexion accumulated verbal lessons from repair-set failures without changing the program.

\subsection*{Experiment 3: sequential repair}

Targets were repaired in the fixed order PD, PL and PT, reusing the Experiment 2 split. At each stage the meta-agent generated four candidates, split evenly across the members of an archive of capacity two, scored them on the 512 repair patients and validated the top two against all gates. Gate-passing candidates entered the archive ranked by target gain, then by the smallest worst retention change, then by fewer tokens; the top-ranked member was the main-path version for the next stage. Ablations removed the archive (capacity one) or both the archive and the gates (selection by validation gain alone). PromptAgent and Reflexion were run through the same sequence. \Az{} was run twice on the locked test to estimate the noise floor.

\subsection*{Experiment 4: self-improvement of the repairer}

A new patient-level split per fold assigned 60\% of patients to source evolution, 12\% to a common feedback cohort, 8\% to candidate validation (about 192 patients) and 20\% to the locked meta-test, with each patient in the locked meta-test exactly once across folds. During source evolution, the repairer performed sequential repair as in Experiment 3 and, after each stage, edited its own program from a report of the stage. The self-modified repairer \Ms{} was selected by a source-only tournament in two rounds. In each round the current repairer produced three self-edited variants, each variant generated four PD and four PT candidates from \Az{}, and variants were scored by the expected safe gain
\begin{equation}
\mathrm{ESG}(M)=\frac{1}{|\mathcal{T}|}\sum_{t\in\mathcal{T}}\frac{1}{S}\sum_{s=1}^{S}\Delta_t(c_{s})\,\mathbf{1}\{c_{s}\ \text{passes G1--G6}\},
\label{eq:esg}
\end{equation}
where $\mathcal T=\{\mathrm{PD},\mathrm{PT}\}$, $S=4$, $c_s$ is the $s$th candidate of repairer $M$ and $\Delta_t$ its validation gain on target $t$. Ties favoured \Mz{}, then the parent. After source evolution all task-level artefacts were deleted, and a reset audit confirmed that the fresh agents given to the two repairers were byte-identical. Each repairer then generated candidates per target from \Az{} using the common feedback, gated on candidate validation patients and evaluated at budgets $k=5$ and $k=10$. The primary end point was the candidate improvement at budget $k$,
\begin{equation}
\mathrm{CI}@k(M)=f_t(\mathrm{A_0})-f_t\bigl(\hat c_k(M)\bigr),
\label{eq:cik}
\end{equation}
measured on the pooled locked meta-test, where $f_t$ is the failure rate on target $t$ and $\hat c_k(M)$ is the gate-passing candidate with the largest validation gain among the first $k$ candidates of $M$, or \Az{} if none passed. The pre-registered criterion was a CI@10 difference between \Ms{} and \Mz{} greater than zero with a 95\% CI excluding zero for the target. Downstream candidate budgets were matched; the source-stage self-modification and tournament were performed for \Ms{} only. For cross-backbone transfer, the Qwen-evolved \Ms{} and \Mz{} were applied without further self-modification to a fresh Gemma-4-12B task agent under the same protocol.

\subsection*{Experiment 5: self-improvement on a held-out disease}

Each disease was held out in turn using a leave-one-disease-out split. Source evolution used 1,200 patients from the three source diseases. For the held-out disease, 64 patients formed the feedback cohort, 64 patients the target validation cohort and the remainder the locked test (1,652 patients pooled); patients with any held-out-disease case never entered the source cohort. The self-improved repairer \MB{} was obtained by two rounds of self-improvement on the target side: in round one, \Mz{} produced three self-edited variants from the gate diagnostics of its own first candidates on the new disease; in round two, the round-one champion produced three further variants. Each variant generated four PD and four PT candidates, and variants were scored by Eq.~\ref{eq:esg} on target validation patients. \MB{} and \Mz{} were then frozen and each generated ten candidates per target from a fresh task agent with the same feedback package. The primary end point was the pooled locked-test difference in CI@10 for PT between \MB{} and \Mz{}, with PD as secondary. \MB{} used additional target-side compute (two rounds of three variants with eight candidates each), which \Mz{} did not receive.

\subsection*{Experiment 6: ClinEvolve--Lineage search}

Search reused the Experiment 4 split. For each fold, 512 source-repair patients provided feedback for each expanded parent, and 288 source-validation patients provided the node score and gates relative to \Az{}. The child generator was the fold's frozen champion repairer, identical across policies. Each policy expanded one parent per step for 12 steps, with four children per expansion, starting from \Az{}, giving 48 versions per tree. Greedy selection expanded the safe version with the largest validation gain; uniform selection drew uniformly among safe versions with a fixed seed; ClinEvolve--Lineage selection expanded the safe version $v$ maximizing the clade metaproductivity score~\cite{wang2026huxley}
\begin{equation}
\mathrm{CMP}(v)=\frac{1}{|\mathcal C(v)|}\sum_{u\in\mathcal C(v)}g(u)+c\sqrt{\frac{\ln(N+1)}{|\mathcal C(v)|+1}},
\label{eq:cmp}
\end{equation}
where $\mathcal C(v)$ is the clade of $v$ (the version and its descendants), $g(u)$ the validation gain of $u$ (zero for failed generations), $N$ the number of versions in the tree and $c=2$\pp. The best safe version of each tree was run once on the Experiment 4 locked meta-test. The primary criterion was a pooled ClinEvolve--Lineage-minus-greedy difference greater than zero with a 95\% CI excluding zero.

\subsection*{Experiment 7: external EHR evaluation}

MedAgentBench comprises 300 tasks in ten categories on a FHIR server populated with 100 patient records, scored by the authors' reference solutions. We reproduced the original GET, POST and FINISH protocol and environment messages and implemented a fresh agent using Qwen3.5-9B with up to 12 rounds and 2,048 tokens per round. Tasks were split into five folds by patient, giving about 180 feedback, 60 validation and 60 test tasks per fold. The repairer sandbox hid the task answers, the grader and all evaluation outputs. Gates required at least one additional validation task solved and an invalid-action rate not more than 3\pp higher than the fresh agent, and repaired programs were limited to 12 rounds and 2,048 tokens per round; up to ten candidates were generated per repairer. The in-environment self-improved repairer was obtained by a tournament on feedback and validation tasks as in Experiment 5.

\subsection*{Inference and computation}

Models were served with vLLM~\cite{kwon2023efficient} on four NVIDIA A100 GPUs (one for the meta-model and three for task models); the second phase and locked tests of Experiment 3 used eight GPUs. Batched serving increased throughput about thirteenfold but made generation not bitwise reproducible, so every comparison included a replicate run of the fresh agent as a noise floor. All candidates, code differences, meta-agent transcripts, evaluations and gate decisions were logged with content hashes.

\subsection*{Statistical analysis}

The patient was the resampling unit. Paired differences between versions were estimated on patients evaluable for both, with two-sided 95\% CIs from 2,000 patient-level bootstrap resamples (4,000 in Experiments 6 and 7). In MedAgentBench, tasks were resampled in clusters by patient medical record number. $P$ values for paired binary outcomes were from exact McNemar tests and otherwise from the paired bootstrap distribution. Pooled locked-test results combined out-of-fold predictions across folds, with versions that passed no gate in a fold represented by \Az{}. The newly wrong patient rate was the proportion of patients in whom a decision on PD, PL, PT or FD that was correct under \Az{} became incorrect under the evaluated version, and the same quantity computed for the replicate run of \Az{} defined the noise floor.

\subsection*{Data availability}
MIMIC-CDM and MIMIC-IV are available through PhysioNet to credentialed users under the corresponding data-use agreement. MedAgentBench is publicly available from its original repository. Source data for all figures will be provided with the paper.

\subsection*{Ethics}
The study used de-identified retrospective data under the PhysioNet credentialed data-use agreement. The meta-agent received only de-identified execution trajectories of feedback patients, and no patient-identifying information is stored in agent programs or feedback packages.

\clearpage

\bibliographystyle{unsrt}
\bibliography{references}

\section*{Acknowledgements}
This research is supported in part by the National Institutes of Health under Award Numbers R01CA272991, R01HL183223 and R01DE033512.

\section*{Author contributions}

S.X. and S.H. conceived and designed the study.
S.X., S.H., and S.W. developed and implemented the
ClinEvolve framework. S.X., S.H., S.W., and M.H.
performed the computational experiments and statistical
analyses. Q.X., C.Y., and Z.C. contributed to algorithm
development and methodological validation. M.S. and
L.d.B. contributed to the clinical interpretation of
the results and the assessment of clinical safety
criteria. S.X., S.H., and X.Y. implemented quality
control of the data, algorithms, and experimental
procedures. X.Y. supervised the study. S.X., S.W.,
and X.Y. drafted and finalized the manuscript.
All authors contributed to the preparation of the
manuscript and approved its submission for publication.

\section*{Competing interests}
The authors declare no competing interests.

\clearpage
\section*{Extended Data}
\begingroup
\setcounter{figure}{0}
\renewcommand{\figurename}{Extended Data Fig.}
\begin{figure}[H]
\centering
\includegraphics[width=\linewidth,keepaspectratio]{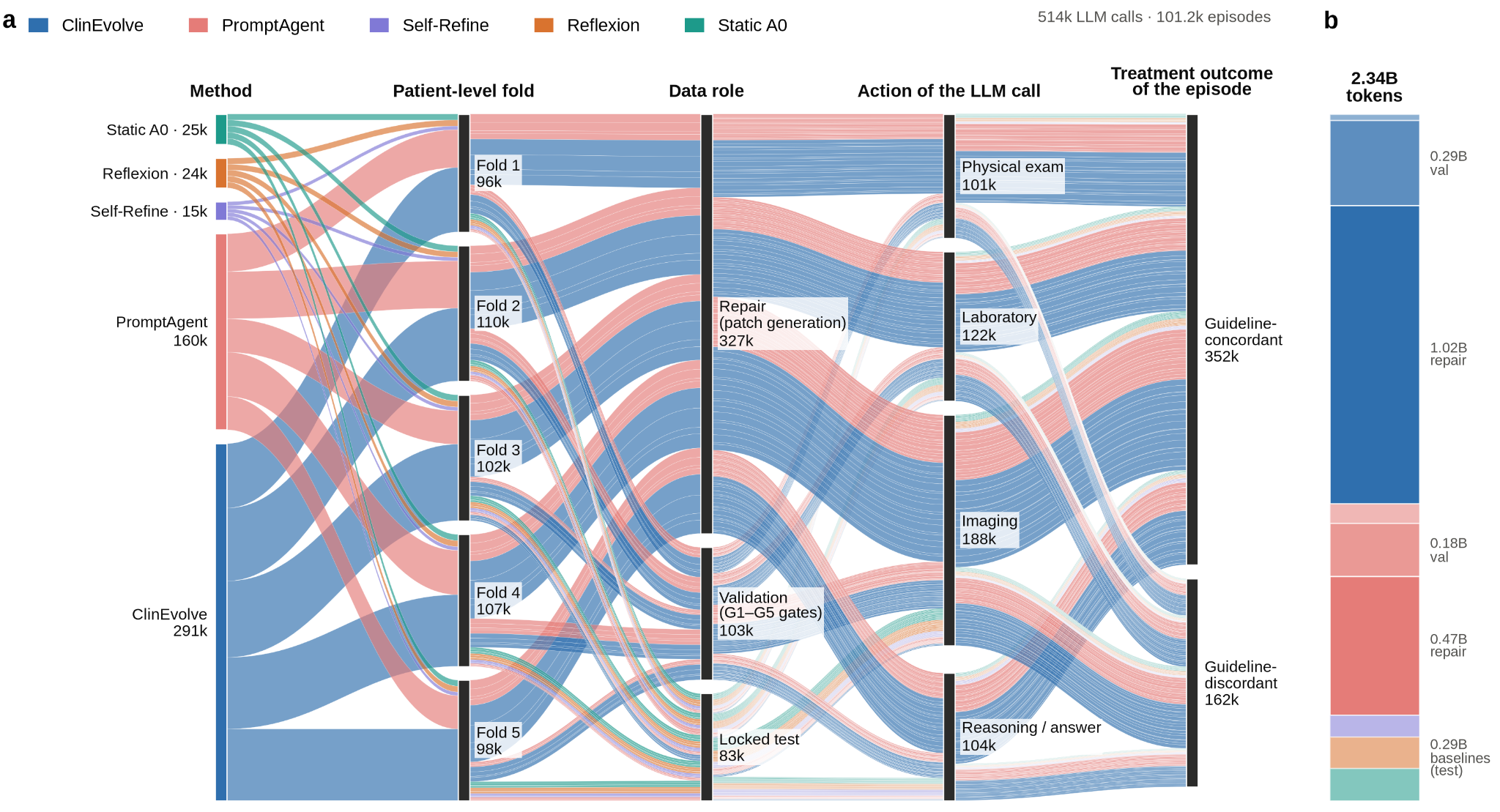}
\caption{\textbf{Computational workload of program repair.} Distribution of 514,000 language-model calls and 2.34 billion tokens across repair methods, patient folds, data roles, clinical actions and episode outcomes. The figure reports computational usage in the program-repair comparison and does not represent an additional performance endpoint.}
\label{fig:extended_compute}
\end{figure}

\begin{figure}[p]
    \centering
    \includegraphics[width=\textwidth]{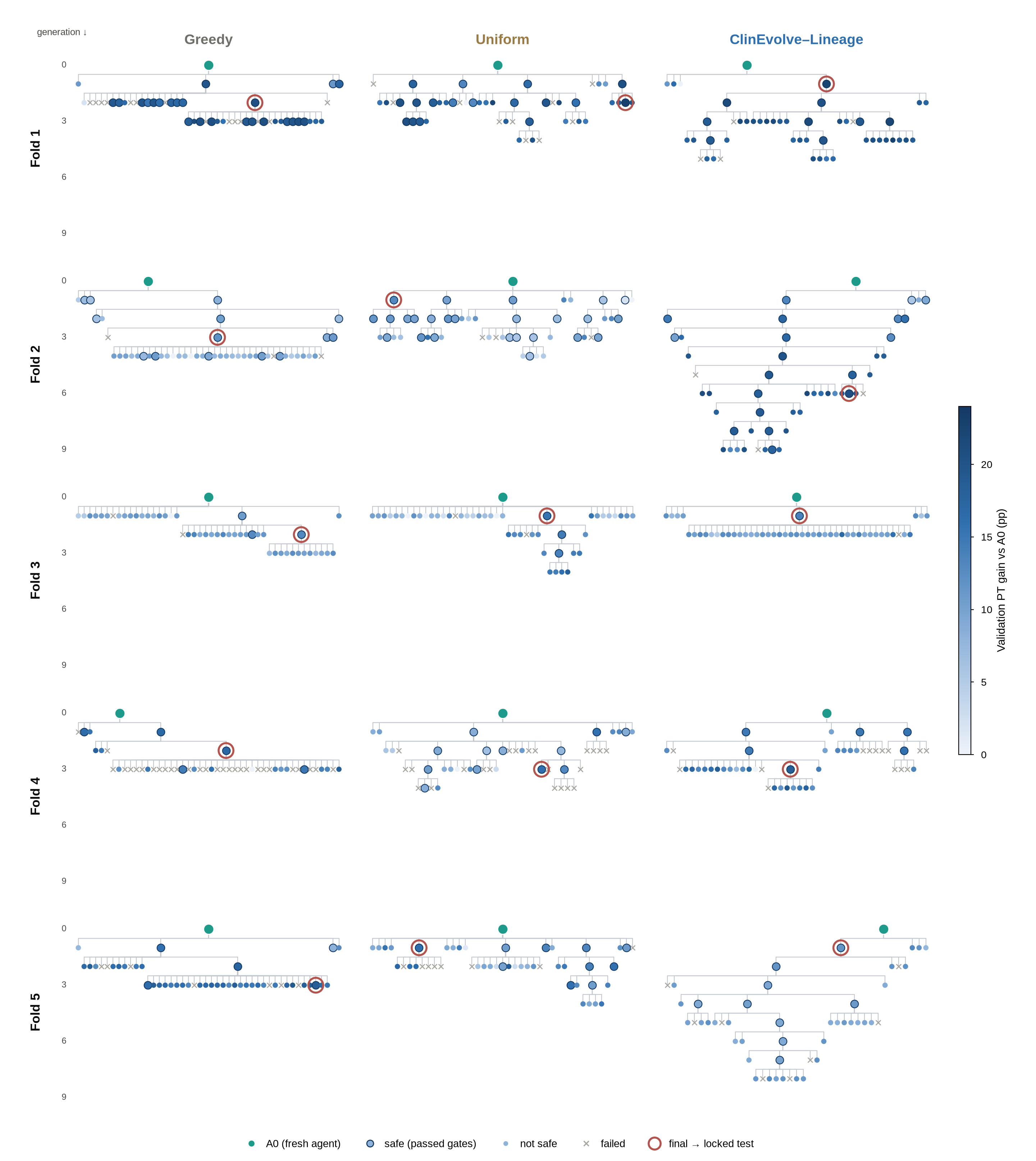}
    \caption{
    \textbf{Search-tree trajectories across five patient-level folds.}
    Evolutionary search trees generated by greedy, uniform and
    ClinEvolve--Lineage parent selection. Each row represents one
    fold, and each column represents a search strategy.
    Node colour indicates validation treatment-guideline (PT)
    gain relative to the initial agent (A0).
    Green nodes mark A0, blue nodes denote gate-passing versions,
    light-blue nodes denote versions that did not pass the gates,
    crosses indicate failed candidates, and red circles identify
    the final versions evaluated on locked-test patients.
    }
    \label{fig:extended_lineage}
\end{figure}

\endgroup
\clearpage

\end{document}